\documentclass[12pt, a4paper]{article}
\usepackage[utf8]{inputenc}
\usepackage[top=2cm, bottom=2cm, left=2.5cm, right=2.5cm]{geometry}
\usepackage{amsmath}
\usepackage{tcolorbox}
\usepackage{ragged2e}     
\usepackage{float}
\usepackage{amssymb}
\usepackage{algorithm}
\usepackage{algpseudocode}
\usepackage{booktabs}
\usepackage{xcolor}
\usepackage{graphicx}
\usepackage{hyperref}
\usepackage{multirow}
\usepackage{longtable}   
\usepackage{geometry}    
\usepackage{lscape}     
\usepackage{tabularx}
\usepackage{array}
\usepackage{cite}
\usepackage{adjustbox}
\usepackage{algorithm}
\usepackage{algpseudocode}
\usepackage{xcolor}
\usepackage{amsmath}
\usepackage{graphicx}
\usepackage{subcaption}

\title{L1-Regularized Logistic Regression and Conditional Mutual Information for Candidate Parent Selection in the K2 Algorithm}

\author{Mehryar Fallahnejad\textsuperscript{1}~, Mohammad Kazemi\textsuperscript{2}\footnote{Corresponding author: Mohammad Kazemi (m.kazemi@guilan.ac.ir)
ORCID: \href{https://orcid.org/my-orcid?orcid=0000-0002-9042-6552}{0000-0002-9042-6552}}
}

\date{}

\begin{document}
	
\maketitle
\vspace*{-1cm}
\begin{center}
{\textsuperscript{1} Department of Statistics, Faculty of Mathematics and Computer Sciences, Allameh Tabataba'i University, Tehran, Iran\\
\textsuperscript{2} Department of Statistics, Faculty of Mathematical Sciences, University of Guilan, Rasht, Iran}
\end{center}

\vspace*{1cm}
\begin{abstract}
Learning the structure of Bayesian networks from data is a fundamental problem in machine learning and statistics. The K2 algorithm is among the most widely used structure-learning methods, but its performance strongly depends on the input node ordering. In this paper, we propose a novel approach to enhance the K2 algorithm by identifying candidate parents for each node. First, we estimate the Markov Blanket of each variable using L1-regularized logistic regression with a LASSO penalty. Next, we select candidate parents based on the Conditional Mutual Information (CMI) criterion, which quantifies the dependency between variables while accounting for confounding factors. This strategy substantially reduces the search space and mitigates the risk of spurious edge inclusion compared to existing methods. Experiments on six benchmark datasets show that the proposed CMI-based method consistently outperforms dependency-based alternatives in both accuracy and edge detection precision.
\end{abstract}


\section{Introduction}

Bayesian networks are probabilistic graphical models that represent conditional independence relationships among random variables through directed acyclic graphs (DAGs) \cite{pearl1988}. In these networks, nodes represent random variables, and directed edges encode conditional dependencies. Learning the structure of a Bayesian network from data is a fundamental task with applications in medical diagnosis, gene regulatory network inference, and causal discovery \cite{friedman1998, spirtes2000}.

Due to their ability to combine prior knowledge with observed data, Bayesian networks are considered powerful tools for modeling uncertainty. They not only enable prediction but also facilitate causal interpretation and the explanation of complex phenomena. However, accurately learning their structure from real-world data is challenging, as such data are often noisy and limited in size.

The structure learning problem in Bayesian networks can be decomposed into two main tasks: structure learning (finding the network topology) and parameter learning (estimating conditional probability distributions) \cite{heckerman1995}. Structure learning is computationally demanding because the space of possible network structures grows super-exponentially with the number of variables, making exhaustive search infeasible even for moderately sized networks. To address this, various approaches have been proposed, including heuristic algorithms, constrained search strategies, and machine learning-based methods \cite{tabar2018}. In addition, statistical criteria and conditional independence tests have been used to reduce the search space. More recently, hybrid methods and scalable optimization approaches have received significant attention for improving both the efficiency and accuracy of structure learning.

The K2 algorithm, introduced by Cooper and Herskovits \cite{cooper1992}, is one of the most widely used structure learning algorithms. It follows a greedy search strategy, starting from an empty network and iteratively adding parents to each node to maximize the network’s posterior probability. However, a major limitation of K2 is its reliance on a pre-specified node ordering, to which its performance is highly sensitive \cite{teyssier2005}. If the node ordering is not specified correctly, the algorithm may lead to incorrect structures and generate spurious edges. To overcome this issue, several methods have been proposed to estimate or optimize node orderings. Evolutionary algorithms \cite{larranaga1996, hsu2002} use genetic algorithms to search for optimal orderings, while heuristic methods \cite{chen2008, hruschka2007} employ various scoring functions to determine parent-child relationships. More recently, dependency-based approaches \cite{tabar2018} have shown promise by first identifying Markov Blankets and then determining candidate parents within these blankets. These approaches have achieved significant improvements in the accuracy of structured models by reducing the complexity of the search space. Ultimately, these advancements have enabled the analysis and modeling of larger and more complex networks with higher efficiency. Additionally, combining K2 algorithm with statistical criteria and mutual information-based techniques can help mitigate the limitations caused by its strong dependency on node ordering.

This paper proposes a novel method for candidate parent selection in the K2 algorithm that combines {L1-regularized\cite{tibshirani1996}} Markov Blanket estimation with the Conditional Mutual Information { (CMI)\cite{cover2006}} criterion. By restricting the search space, this approach improves both the accuracy and efficiency of Bayesian network structure learning. Unlike conventional methods that rely solely on simple mutual information \cite{chen2008}, the proposed method better accounts for complex dependencies and the influence of hidden variables. Specifically, the integration of L1-regularized logistic regression ensures more accurate Markov Blanket estimation, while the CMI criterion enhances the reliability of parent selection by preventing the inclusion of spurious edges. Our key contributions are as follows:

\begin{itemize}
\item Traditional scoring criteria often capture only simple pairwise dependencies, failing to model more complex conditional relationships. By leveraging CMI, our method measures the dependency between variables while accounting for the influence of others. This leads to more accurate learned structures and reduces spurious edges, effectively distinguishing between direct and indirect relationships.

\item Accurate estimation of the Markov Blanket is essential, as it contains all the necessary information to predict a given node. We employ L1-regularized logistic regression (LASSO penalty), which enables computationally efficient estimation and automatic feature selection. This approach retains only truly relevant variables while discarding irrelevant ones, thereby narrowing the search space for structure learning.
\end{itemize}

To assess the effectiveness of the proposed method, we performed experiments on benchmark datasets. The results show that, compared with existing approaches—including the dependency-based method in \cite{RezaeiTabar2019} and the node-ordering strategy in \cite{ko2014}—our approach achieves higher accuracy in reconstructing the true network structure, identifying more true edges while maintaining reasonable computational efficiency. It also substantially lowers the risk of introducing spurious edges, which is particularly important in sensitive domains such as gene networks and medical diagnosis. Furthermore, the reduced search space resulting from accurate Markov Blanket estimation contributes to its improved computational efficiency.

The remainder of this paper is organized as follows. Section~\ref{sec:preliminaries} introduces the preliminaries. Section~\ref{sec:method} presents the proposed method.
Section~\ref{sec:empirical} reports the empirical results, and Section~\ref{sec:conclusion} concludes the paper.

\section{Preliminaries}
\label{sec:preliminaries}
\subsection{Bayesian Networks and Markov Blankets}
A Bayesian network is defined as a pair \( (G, \Theta) \) where \( G = (V, E) \) is a directed acyclic graph (DAG) with nodes \( V \) encoding random variables and edges \( E \) representing conditional dependencies, while the parameter set \(\Theta\) specifies the conditional probability distribution associated with each variable.

\begin{figure}[ht]
	\centering
	\includegraphics[width=3.5in, height=3.2in]{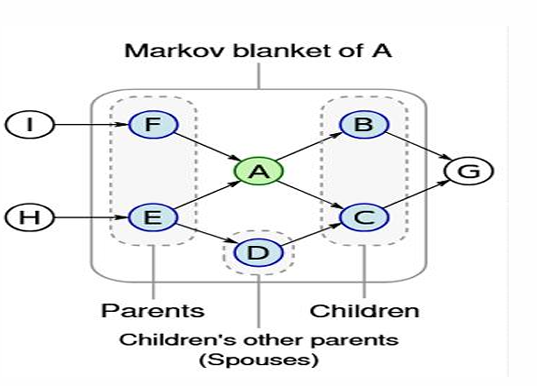}
	\caption{View of the Markov blanket.}
	\label{fig1}
\end{figure}

 Let \( V \) denote the set of variables in the dataset. For any \( X, Y \in V \),
	\[
	X \in MB(Y) \iff X \not\perp Y \mid V \setminus \{X, Y\},
	\]
where \( MB(Y) \) denotes the Markov blanket of \( Y \). {In other words, a variable $X$ belongs to the Markov blanket of $Y$ (denoted as $MB(Y)$) if and only if $X$ and $Y$ are conditionally dependent given all other remaining variables in the network, i.e., $V \setminus \{X, Y\}$.}
The Markov blanket of a variable $ X $ in a Bayesian network is the minimal set of variables that renders $ X $ conditionally independent of all other variables in the network.
In a Bayesian network, $\mathrm{MB}(X)$ consists of the parents of $X$, the children of $X$, and the co-parents (i.e., the other parents of $X$'s children). The Markov blanket thus forms a local boundary around $X$, allowing accurate prediction of $X$ based solely on the variables within it. This property significantly reduces the computational complexity of probabilistic inference. Since the relationships between variables are transmitted only through parents, children, and co-parents, the Markov blanket provides the most complete information needed for \(X\). Figure~\ref{fig1} illustrates the Markov blanket of a variable.

\subsection{The K2 Algorithm}
The K2 algorithm searches for the Bayesian network structure \( G^* \) that maximizes \( P(G^*|D) \), where \( D \) is the observed dataset. Given a node ordering, the algorithm greedily adds parents to each node until no improvement in the scoring function is achieved.

The K2 scoring function for a node \( X_i \) with parent set { \( \mathrm{Pa}_i \)} is defined as
\setcounter{equation}{0} 
\begin{equation*}
\text{Score}(X_i,  \mathrm{Pa}_i) = 
\prod_{j=1}^{q_i} \left[ \frac{\Gamma(a_{ij})}{\Gamma(a_{ij} + N_{ij})} \right] 
\prod_{k=1}^{r_i} \left[ \frac{\Gamma(a_{ijk} + N_{ijk})}{\Gamma(a_{ijk})} \right],
\label{eq:score}
\end{equation*}
where \( q_i \) is the number of parent configurations, \( r_i \) is the number of states of \( X_i \), 
\( a_{ijk} > 0 \) are Dirichlet prior hyperparameters, and \( N_{ijk} \) are the observed counts of \( X_i = k \) given the \( j \)-th configuration of  { $\mathrm{Pa}_i$}.

 Let $X_i$ be a discrete node with $r_i$ possible states and let $q_i$ denote 
	the number of parent configurations of node $i$ in graph $G$. 
	For each parent configuration $j = 1, \dots, q_i$, define
	\[
	\theta_{ijk} = P(X_i = k \mid \mathrm{Pa}_i = j), 
	\qquad k = 1, \dots, r_i,
	\]
	where $\mathrm{Pa}_i$ denotes the set of parents of node $i$ in graph $G$, and
	\[
	\sum_{k=1}^{r_i} \theta_{ijk} = 1.
	\]
	
	Let $N_{ijk}$ be the number of observations in the dataset $D$ 
	for which $X_i = k$ and the parents of node $i$ are in their 
	$j$-th configuration. Also define
	\[
	N_{ij} = \sum_{k=1}^{r_i} N_{ijk}.
	\]
	Assuming multinomial sampling, the likelihood for node $i$ 
	and parent configuration $j$ is
	\[
	P(D_{ij} \mid \boldsymbol{\theta}_{ij}) 
	= \frac{N_{ij}!}{\prod_{k=1}^{r_i} N_{ijk}!}
	\prod_{k=1}^{r_i} \theta_{ijk}^{N_{ijk}}.
	\]
	We assume a Dirichlet prior over the parameter vector
	\[
	\boldsymbol{\theta}_{ij} 
	= (\theta_{ij1}, \dots, \theta_{ijr_i}),
	\]
	such that
	\[
	\boldsymbol{\theta}_{ij} 
	\sim \mathrm{Dir}(a_{ij1}, \dots, a_{ijr_i}),
	\]
	where $a_{ijk} > 0$ are hyperparameters.

The marginal likelihood of the data for node $i$ under parent configuration $j$ can be obtained by integrating the multinomial likelihood with a Dirichlet prior over the parameter space:{
\begin{equation}\label{eq2}
	P(D_{ij} \mid G) = \int_{\Theta_{ij}} \left( \prod_{k=1}^{r_i} \theta_{ijk}^{N_{ijk}} \right) \mathrm{Dir}(\boldsymbol{\theta}_{ij} \mid \mathbf{a}_{ij}) \, d\boldsymbol{\theta}_{ij},
\end{equation}
where $\Theta_{ij} = \left\{ \boldsymbol{\theta}_{ij} \in [0, 1]^{r_i} : \sum_{k=1}^{r_i} \theta_{ijk} = 1 \right\}$ represents the standard $(r_i - 1)$-dimensional probability simplex, and $\boldsymbol{\theta}_{ij} = (\theta_{ij1}, \dots, \theta_{ij r_i})$ are the conditional probabilities of $X_i$ given the $j$-th parent configuration. The term $\mathrm{Dir}(\boldsymbol{\theta}_{ij} \mid \boldsymbol{a}_{ij})$ denotes the density of Dirichlet distribution that is defined as:}
\[
\mathrm{Dir}(\boldsymbol{\theta}_{ij} \mid \boldsymbol{a}_{ij}) 
= \frac{1}{B(\boldsymbol{a}_{ij})} \prod_{k=1}^{r_i} \theta_{ijk}^{a_{ijk}-1},
\qquad 
B(\boldsymbol{a}_{ij}) = \frac{\prod_{k=1}^{r_i} \Gamma(a_{ijk})}{\Gamma\!\left(\sum_{k=1}^{r_i} a_{ijk}\right)}.
\]

Substituting the Dirichlet density into Eq.~\eqref{eq2} yields
\begin{align*}
P(D_{ij} \mid G) 
&= \frac{1}{B(\boldsymbol{a}_{ij})} 
\int \prod_{k=1}^{r_i} \theta_{ijk}^{\,N_{ijk} + a_{ijk} - 1} 
\, d\boldsymbol{\theta}_{ij} \\
&= \frac{1}{B(\boldsymbol{a}_{ij})} \cdot B(\boldsymbol{a}_{ij} + \boldsymbol{N}_{ij}) \\
&= \frac{B(\boldsymbol{a}_{ij} + \boldsymbol{N}_{ij})}{B(\boldsymbol{a}_{ij})},
\end{align*}
where \( B(\cdot) \) denotes the multivariate Beta function, and \( \boldsymbol{N}_{ij} = (N_{ij1}, \ldots, N_{ijr_i}) \). Using the closed form of the multivariate Beta function, this expression simplifies to
\begin{equation}
P(D_{ij} \mid G) = 
\frac{\prod_{k=1}^{r_i} \Gamma(a_{ijk} + N_{ijk})}
{\Gamma\!\left(\sum_{k=1}^{r_i} (a_{ijk} + N_{ijk})\right)}
\cdot
\frac{\Gamma\!\left(\sum_{k=1}^{r_i} a_{ijk}\right)}
{\prod_{k=1}^{r_i} \Gamma(a_{ijk})}.
\label{eq:marginal}
\end{equation}

Thus, by multiplying the marginal likelihoods over all nodes and all parent configurations, the overall score of the network becomes
\begin{equation}
P(D \mid G) = \prod_{i=1}^n \prod_{j=1}^{q_i} 
\frac{\prod_{k=1}^{r_i} \Gamma(a_{ijk} + N_{ijk})}
{\Gamma\left(\sum_{k=1}^{r_i} (a_{ijk} + N_{ijk})\right)}
\cdot
\frac{\Gamma\left(\sum_{k=1}^{r_i} a_{ijk}\right)}
{\prod_{k=1}^{r_i} \Gamma(a_{ijk})}
\label{eq:overall}.
\end{equation}

In the \textsc{K2} scoring metric, a uniform prior is typically assumed, i.e.
\( a_{ijk} = 1 \) for all \( i, j, k \).
In this case, we have \( \Gamma(1) = 0! = 1 \) and consequently 
{$\sum_{k=1}^{r_i} a_{ijk} = r_i$.}

\subsection{L1-Regularized Markov Blanket Estimation}

To estimate the Markov blanket of each variable, we use L1-regularized logistic
regression. Let \(\mathbf{X}=(X_1,\ldots,X_p)\) denote the vector of \(p\) variables.
For a target variable \(X_j\), define
\[ \mathbf{X}_{-j} = (X_1,\ldots,X_{j-1},X_{j+1},\ldots,X_p), \]
that is, the vector of all variables except \(X_j\).

{
		Suppose that (N) observations \(\{\mathbf{x}^{i}\}_{i=1}^{N}\) are available, where \(\mathbf{x}^{i}=(x_1^{i},\ldots,x_p^{i})^\top\) denotes the \(i\)th observation, and each \(x_j^{i}\in\{0,1\}\) is a binary variable. Let \(\boldsymbol{\theta}_j\) denote the vector of logistic regression coefficients associated with node \(j\). The candidate predictor set for the binary target variable \(X_j\) is determined by estimating \(\boldsymbol{\theta}_j\) through the following \(L_1\)-regularized optimization problem:
		\begin{equation} 
		\label{eq:mb-estimation} \hat{\boldsymbol{\theta}}_j = \arg\min_{\boldsymbol{\theta}_j} \left\{ \operatorname{NLL}(\boldsymbol{\theta}_j) + \lambda\|\boldsymbol{\theta}_j\|_1 \right\}, 
		\end{equation}	
	where $\lambda\geq0$ is the tuning parameter that controls the strength of the
	$L_1$ penalty and, consequently, the sparsity of the resulting estimator. The negative log-likelihood is given by
		$$
		\operatorname{NLL}(\boldsymbol{\theta}_j)
		=
		-\sum_{i=1}^{N}
		\left[
		x_j^{i}\log p_j^{i}
		+
		(1-x_j^{i})\log(1-p_j^{i})
		\right],
		$$
		where $p_j^{i}$ denotes the model-based probability that $X_j=1$ for the $i$th
		observation. For a binary target variable, this probability is given by
		\begin{equation}
		p_j^{i} = P\!\left(X_{j}^{i}=1\mid\mathbf{X}_{-j}^{i},\boldsymbol{\theta}_j\right)
		= \frac{1}{1+\exp\!\left(-\boldsymbol{\theta}_j^\top\mathbf{X}_{-j}^{i}\right)}.
		\end{equation}
}
For multinomial variables with \(k\) states, we have
\[
P\!\left(X_j^i = c \mid \mathbf{X}_{-j}^i, \boldsymbol{w}_j\right) 
= \frac{\exp\!\left(\boldsymbol{w}_{jc}^\top \mathbf{X}_{-j}^i\right)}
{\sum_{c'=1}^{k} \exp\!\left(\boldsymbol{w}_{jc'}^\top \mathbf{X}_{-j}^i\right)}.
\]
where $\boldsymbol{w}_{jc}$ denotes the parameter vector associated with state $c$ of variable $X_j$.

For the Gaussian case, Eq.~(\ref{eq:mb-estimation}) reduces to a quadratic optimization problem subject to linear constraints. 
In contrast, for the binary (or multinomial) case, the objective function is non-quadratic but remains convex~\cite{schmidt2010}. 
These constraints enforce sparsity by driving many coefficients exactly to zero~\cite{tibshirani1996}, making the method effective for variable selection. In the multinomial case, the maximum likelihood estimators (MLEs) are obtained via the iteratively reweighted least squares (IRLS) algorithm\cite{holland1977}. 

{
	Let $MB_j = MB(X_j)$ denote the Markov blanket of $X_j$, where $MB_j \subseteq \mathbf{X}_{-j}$. The estimated Markov blanket, denoted by $\widehat{MB}_j$, is defined as the set of indices corresponding to the non-zero entries of the $L_1$-regularized estimator $\hat{\boldsymbol{\theta}}_j$:
\begin{equation}
\widehat{MB}_j = \left\{ k \neq j : \hat{\theta}_{jk} \neq 0 \right\}.
\end{equation}
}

A critical aspect of  Eq.~(\ref{eq:mb-estimation}) is the selection of the regularization strength \(\lambda\). { For a network with \(p\) nodes, the L1-regularized solution and its associated score are evaluated along the regularization path, ranging from \(\lambda_{\max}\)—the value at which all non-bias coefficients shrink to zero—down to a small positive lower bound \(\lambda_{\min} = 10^{-4} \times \lambda_{\max}\).} Larger values of \(\lambda\) enforce stronger sparsity, potentially excluding relevant variables, whereas smaller values produce denser candidate blankets, reducing the risk of missing true parents at the expense of increased computational cost.

{The optimal value of \(\lambda\) is selected via \(5\)-fold cross-validation. Candidate values of \(\lambda\) are searched over a logarithmically spaced grid of \(100\) values spanning the interval \([\lambda_{\min}, \lambda_{\max}]\). The final parameter is chosen as the one minimizing the mean out-of-sample prediction error. This systematic selection procedure enhances the stability of the estimated Markov blankets.  In Section~\ref{sec:empirical}, we present a sensitivity analysis confirming the robustness of the learned network structures against variations in \(\lambda\).}

\section{Proposed Method: CMI-based Candidate Parent Selection}
\label{sec:method}

\subsection{CMI and Conditional Entropy}

Mutual information quantifies the amount of information that one random variable contains about another. 
For discrete variables \(X\) and \(Y\), mutual information is defined as:
\begin{equation}
I(X; Y) = \sum_{x,y} P(x,y) \log \frac{P(x,y)}{P(x)P(y)}.
\end{equation}
where $ P(x) $ and $ P(y) $ are the probability distribution of random variables $ X $ and $ Y $, respectively, and $ P(x,y) $ is the joint probability distribution of the two random variables $ X $ and $ Y $.

CMI generalizes this concept by measuring the amount of information shared between \(X\) and \(Y\) given a conditioning variable (or set of variables) \(Z\) as 

\begin{equation}\label{eq9}
I(X; Y \mid Z) 
= 
\sum_{x,y,z} 
P(x,y,z) 
\log 
\frac{P(x,y \mid z)}{P(x \mid z)P(y \mid z)}.
\end{equation}

 CMI admits the equivalent entropy-based representation:
	\begin{equation} \label{eq10}
	I(X; Y \mid Z) 
	= 
	H(Y \mid Z) - H(Y \mid X,Z),
	\end{equation}	
	where conditional entropy is defined as:
	\begin{equation*} \label{eq8}
	H(Y \mid Z) 
	= 
	- \sum_{y,z} P(y,z) \log P(y \mid z).
	\end{equation*}
	
{Although conditional entropy is written with a designated target variable, this does not introduce any asymmetry in the value of conditional mutual information. For any fixed conditioning set \(Z\), CMI remains symmetric:
\[
I(X;Y \mid Z) = I(Y;X \mid Z).
\]

Therefore, the asymmetry used in our directional criterion does not arise from the entropy decomposition itself. It arises solely because the two candidate directions are evaluated using different conditioning sets, namely
\[
Z_Y=MB(Y) \setminus \{X\}
\quad \text{and} \quad
Z_X=MB(X) \setminus \{Y\}.
\]
Accordingly, the resulting asymmetry is interpreted only as a local heuristic preference, rather than as an intrinsic asymmetry of conditional mutual information or a formal causal guarantee.}

In the proposed method, contingency table (Table~\ref{tab:contingency_cmi}) is used to compute the CMI. 
The table entries, denoted by \( d_{ij} \) (or \( d_{ijk} \) when a conditioning variable \( Z \) is involved), represent the frequency counts of joint occurrences of variable states.
These counts are transformed into empirical probability distributions as follows:
\begin{equation}
P(z_k) = \frac{\sum_{i,j} d_{ijk}}{N}, \quad 
P(x_i, y_j) = \frac{\sum_{k} d_{ijk}}{N}, \quad 
P(x_i, y_j, z_k) = \frac{d_{ijk}}{N}, \quad 
N = \sum_{i,j,k} d_{ijk}.
\end{equation}

Here, $d_{ijk}$ denotes the number of observations in the dataset 
	where $X_i = x_i$, $Y_j = y_j$, and $Z_k = z_k$ simultaneously. 
	Similarly, $d_{ij} = \sum_k d_{ijk}$ is the count of observations 
	where $X_i = x_i$ and $Y_j = y_j$, regardless of $Z_k$.

Using these probabilities, CMI is evaluated according to Equations~\eqref{eq9} and~\eqref{eq10}. 
Therefore, while the structure of the contingency table remains unchanged, its role shifts from providing likelihood scores to supplying the empirical distributions required for CMI-based parent selection in Bayesian network structure learning.

\begin{table}[ht]
	\centering
	\caption{Cell counts.}
	\label{tab:contingency_cmi}
	\footnotesize
	\renewcommand{\arraystretch}{1.15}
	\setlength{\tabcolsep}{8pt}
	\begin{tabular}{lcccccc}
		\toprule
		\textbf{$x\backslash y$} & \textbf{$x_1$} & \textbf{$x_2$} & \textbf{$\cdots$} & \textbf{$x_{k_1}$} \\
		\midrule
		$y_1$ & $d_{11}$ & $d_{12}$ & $\cdots$ & $d_{1k_1}$ \\
		$y_2$ & $d_{21}$ & $d_{22}$ & $\cdots$ & $d_{2k_1}$ \\
		$\vdots$ & $\vdots$ & $\vdots$ & $\ddots$ & $\vdots$ \\
		$y_{k_2}$ & $d_{k_2 1}$ & $d_{k_2 2}$ & $\cdots$ & $d_{k_2 k_1}$ \\
		\bottomrule
	\end{tabular}
\end{table}
\newpage
\subsection{CMI-Based Criterion and Decision Rule for Parent--Child Relationships}
\label{sec:entropy_reduction_parent_selection}
	{
To provide a local preference for orienting an unresolved undirected edge \(X - Y\), we define a directional score based on conditional entropy reduction. 
For each candidate orientation, the score measures the reduction in uncertainty of the target variable when the other endpoint is included in its local conditioning context. Equivalently, these directional scores can be expressed in terms of conditional mutual information (CMI).

For the candidate direction \(X \to Y\), we define the score as
\begin{align}
	CMI(X \to Y) &= H\bigl(Y \mid \widehat{MB}(Y) \setminus \{X\}\bigr) - H\bigl(Y \mid \widehat{MB}(Y)\bigr),\\ \nonumber
	&= I\bigl(X; Y \mid \widehat{MB}(Y) \setminus \{X\}\bigr).
	\label{eq:score_xy}
\end{align}
Similarly, for the reverse direction \(Y \to X\), the score is
\begin{align}
	CMI(Y \to X) &= H\bigl(X \mid \widehat{MB}(X) \setminus \{Y\}\bigr) - H\bigl(X \mid \widehat{MB}(X)\bigr),\\ \nonumber
	&= I\bigl(X; Y \mid \widehat{MB}(X) \setminus \{Y\}\bigr).
	\label{eq:score_yx}
\end{align}

Because the two scores are evaluated under different local conditioning sets, their comparison does not provide a general theoretical guarantee for identifying the true edge direction. The proposed score is therefore not a formal identifiability criterion. Instead, it is used strictly as a local heuristic preference based on possible asymmetries in local dependency patterns. Specifically, \(CMI(X \to Y)\) measures the reduction in uncertainty about \(Y\) obtained by adding \(X\) to the local conditioning set of \(Y\). A larger value indicates a greater entropy reduction under the corresponding local context. This asymmetry is not interpreted as evidence or as a formal proof of direction.

The score may be uninformative when the two candidate directions induce identical or nearly identical local conditioning contexts. This situation may arise, for example, for isolated edges or other locally symmetric configurations. To avoid unstable directional assignments in such cases, we introduce a numerical tolerance threshold, $\epsilon$, and define the orientation rule as follows:
\begin{align}
& CMI(X \to Y) - CMI(Y \to X) > \epsilon \implies X \to Y,\\
& CMI(Y \to X) - CMI(X \to Y) > \epsilon \implies Y \to X,\\
& \bigl|CMI(X \to Y) - CMI(Y \to X)\bigr| \leq \epsilon
\implies \text{no direction is assigned}.
\end{align}

In our implementation, we set the numerical tolerance to $\epsilon = 10^{-5}$. Thus, only sufficiently large differences between the two directional scores are considered evidence for a strict orientation, whereas differences within the tolerance range are treated as inconclusive.

Importantly, this score-based criterion is applied only after the standard structural orientation rules, including v-structure identification and separating-set-based collider orientation, have been exhausted. Accordingly, the proposed criterion should be regarded as a practical local tie-breaking heuristic for otherwise unresolved edges, rather than as a universally valid directional orientation criterion. Its empirical utility is evaluated in Section~\ref{sec:empirical} using benchmark networks.

	\subsection{Integrated Orientation Procedure}
	\label{sec:integrated_orientation}
	The overall orientation procedure follows a multi-stage framework that integrates structural constraint-based orientation with the local entropy-reduction heuristic defined in Section~\ref{sec:entropy_reduction_parent_selection}. The procedure is designed to prioritize high-confidence structural orientations while treating unresolved edges conservatively. The main stages are described below:
	
	\begin{itemize}
		\item \textbf{Stage 1: Skeleton Learning and Independence Testing} \\
		First, the undirected skeleton $\mathcal{G}_{\text{skel}}$ of the underlying graphical structure is estimated using $L_1$-regularized screening followed by standard conditional-independence tests within the estimated Markov blankets. These tests also provide and store the separating sets $\text{Sep}(X, Y)$ for all non-adjacent pairs, required for the subsequent collider-orientation stage.
		
		\item \textbf{Stage 2: Structural Collider Orientation} \\
		Unshielded colliders (v-structures) are identified based on the learned skeleton and the corresponding separating sets. For an unshielded triple $X - Z - Y$ where $X$ and $Y$ are non-adjacent, if 
		\[
		Z \notin \text{Sep}(X, Y),
		\]
		the triple is oriented as:
		\[
		X \to Z \leftarrow Y.
		\]
		This stage is prioritized because the resulting orientations are structurally compelled and do not depend on the heuristic scoring metric.
		
		\item \textbf{Stage 3: Logical Propagation (Meek's Rules)} \\
		After collider orientations have been established, standard logical propagation rules (Meek's orientation rules) are applied to orient additional edges implied by the partially directed graph. These rules prevent the formation of new directed cycles and spurious unshielded colliders, ensuring that all orientation decisions remain fully consistent with the established structure.
		
		\item \textbf{Stage 4: Entropy-Based Scoring of Unresolved Edges} \\
	For each remaining unresolved edge $X-Y$ that cannot be oriented by the preceding structural rules, the directional CMI-based scores and the corresponding decision rule described in subsection~\ref{sec:entropy_reduction_parent_selection} are applied. Specifically, the two candidate orientations are evaluated using the local conditioning sets associated with the endpoints of the edge. The edge is then oriented according to the tolerance-based criterion defined in subsection~\ref{sec:entropy_reduction_parent_selection}. If the difference between the two directional scores does not exceed the specified tolerance, the edge is left unoriented to avoid an unstable directional assignment.
\end{itemize}

Algorithm \ref{alg:main} provides a complete summary of the overall structure learning pipeline.
	
\begin{algorithm}[H] 
	\caption{Proposed Structure Learning Procedure}
	\label{alg:main}
	{
	\begin{algorithmic}[1]
		\Require Dataset $\mathcal{D}$ with variables $\mathbf{X} = \{X_1, \ldots, X_p\}$, tolerance threshold $\epsilon$.
		\Ensure Learned DAG structure $\mathcal{G}$
		\State Initialize an empty undirected graph $\mathcal{G}_{\text{skel}} = (\mathbf{X}, \emptyset)$.
\State \textbf{// Phase 1: Markov Blanket \& Skeleton Estimation}
		\For{each variable $X_j \in \mathbf{X}$}
		\State Estimate $\widehat{MB}(X_j)$ using $L_1$-regularized logistic regression.
		\EndFor
		\State Form $\mathcal{G}_{\text{skel}}$ and determine separating sets $\text{Sep}(X_i, X_j)$ via conditional independence tests within candidate neighborhoods.
		\State \textbf{// Phase 2: Structural Orientations (v-structures \& Meek's Rules)}
		\For{each unshielded triple $X_i - X_k - X_j$ in $\mathcal{G}_{\text{skel}}$}
		\If{$X_k \notin \text{Sep}(X_i, X_j)$}
		\State Orient the triple as $X_i \to X_k \leftarrow X_j$.
		\EndIf
		\EndFor
		\State Apply Meek's orientation rules to propagate compelled edges.
		\State \textbf{// Phase 3: Local Directional Heuristic on Unresolved Edges}
		\For{each remaining unoriented edge $X_i - X_j$ in $\mathcal{G}_{\text{skel}}$}
		\State Define $Z_j = \widehat{MB}(X_j) \setminus \{X_i\}$ and $Z_i = \widehat{MB}(X_i) \setminus \{X_j\}$.
		\State Compute $CMI(X_i \to X_j) = H(X_j \mid Z_j) - H(X_j \mid \widehat{MB}(X_j))$.
		\State Compute $CMI(X_j \to X_i) = H(X_i \mid Z_i) - H(X_i \mid \widehat{MB}(X_i))$.
		\If{$CMI(X_i \to X_j) - CMI(X_j \to X_i) > \epsilon$}
		\State Orient the edge as $X_i \to X_j$.
		\ElsIf{$CMI(X_j \to X_i) - CMI(X_i \to X_j) > \epsilon$}
		\State Orient the edge as $X_j \to X_i$.
		\Else
		\State Leave the edge $X_i - X_j$ unoriented \Comment{Abstention rule}
		\EndIf
		\EndFor
		\State Apply Meek's orientation rules again to propagate orientations.
		\State \textbf{// Phase 4: Topological Ordering \& K2 Refinement}
		\State Derive a preliminary topological node ordering from the directed skeleton.
		\State Apply the K2 search algorithm guided by the node ordering and candidate parent sets to obtain $\mathcal{G}$.
		\State Check and eliminate any remaining directed cycles to ensure a valid DAG.
		\State \Return $\mathcal{G}$
	\end{algorithmic}
}
\end{algorithm}

This multi-stage framework ensures that high-confidence structural orientations are
preserved, whereas the entropy-reduction heuristic is applied only to unresolved edges
retained in the estimated skeleton. The conditional-independence-based skeleton
estimation step removes co-parent (spouse) pairs that are not directly adjacent.
Therefore, co-parent links are neither oriented by the subsequent orientation rules nor
reintroduced during the final structure-learning stage, provided that the admissible
parent sets in the K2 algorithm are restricted to the retained skeleton adjacencies.

In particular, the proposed score is used as a local heuristic preference rather than as a
formal causal-identifiability criterion. Consequently, an edge is left unoriented whenever
the difference between the two directional scores is statistically negligible or
insufficiently stable. }

	\subsection{Transforming a Directed Graph into a Directed Acyclic Graph (DAG)}
	
	Although the K2 algorithm is designed to learn the structure of a
	Bayesian network, directed cycles may arise in the present framework
	during the integration of the orientations obtained in the preceding
	stages. Therefore, a post-processing step is applied to ensure that the
	final structure satisfies the acyclicity requirement of Bayesian
	networks.
	
	Cycle detection is performed using the Depth-First Search (DFS)
	algorithm. According to {Theorem~1 in Section~6, p.~603 of~\cite{cormen2001},}
	a directed graph is acyclic if and only if a DFS traversal reveals no back
	edges.\\
	
	\noindent \textbf{Theorem 1} \cite{cormen2001}.
	A directed graph \(G\) is acyclic if and only if a depth-first search of
	\(G\) yields no back edges.\\
	
	{A back edge connects a node to one of its ancestors in the current DFS
	path. Its presence therefore indicates a directed cycle.
	
	In our framework, the scores generated by the preceding K2-based
	scoring procedure are used as relative weights for the directed edges.
	When a directed cycle is detected, the edge with the smallest weight
	within that cycle is removed. This procedure preferentially preserves
	the stronger dependencies indicated by the scoring stage while
	eliminating the cycle. The process is repeated until no directed cycle
	remains. The complete procedure is summarized in Algorithm~\ref{alg:dag}, which is
	adapted from the cycle-removal procedure reported in
	\cite{RezaeiTabar2019}.
	
For an edge \(u\to v\) belonging to a detected directed cycle, its weight is defined as the decrease in the local K2 family score resulting from the removal of \(u\) from the current parent set of
\(v\):
\[
w(u,v)=
S_{\mathrm{K2}}\bigl(v,\operatorname{Pa}_{G}(v)\bigr)
-
S_{\mathrm{K2}}
\bigl(v,\operatorname{Pa}_{G}(v)\setminus\{u\}\bigr).
\]
Thus, the edge whose removal causes the smallest decrease in the K2 score is removed from the detected cycle. Since the parent sets may change after an edge removal, the edge weights are evaluated using the current graph. To make the procedure deterministic, a fixed total order is imposed on the nodes. This order is used both for selecting the starting node and for visiting outgoing neighbors during DFS. Ties between edges with equal weights are resolved lexicographically according to the same fixed order. After each edge removal, DFS is restarted on the updated graph. }
	
\begingroup
\renewcommand{\textproc}[1]{\textnormal{#1}}

\begin{algorithm}[H]
	\caption{Deterministic Construction of a Directed Acyclic Graph}
	\label{alg:dag}
	
	{
		\begin{algorithmic}[1]
			
			\Require A directed graph \(G=(V,E)\), the local K2 family score
			\(S_{\mathrm{K2}}\), and a fixed total order \(\prec\) on \(V\)
			
			\Ensure A directed acyclic graph (DAG)
			
			\Loop
			\State Remove all temporary and permanent marks
			\State \(C \gets \Call{Find Cycle}{G,\prec}\)
			
			\If{\(C=\varnothing\)}
			\State \Return \(G\)
			\EndIf
			
			\ForAll{edges \((u,v)\in C\)}
			\State \(\displaystyle
			w(u,v) \gets
			S_{\mathrm{K2}}
			\bigl(v,\operatorname{Pa}_{G}(v)\bigr)
			-
			S_{\mathrm{K2}}
			\bigl(v,\operatorname{Pa}_{G}(v)\setminus\{u\}\bigr)
			\)
			\EndFor
			
			\State \(\displaystyle
			e^{*}\gets
			\operatorname*{arg\,min}_{e\in C}
			\bigl(w(e),e\bigr)
			\)
			\Comment{ties are resolved lexicographically using \(\prec\)}
			
			\State \(E\gets E\setminus\{e^{*}\}\)
			\EndLoop
			
\Function{Find Cycle}{$G,\prec$}

			\ForAll{nodes \(u\in V\), in increasing order under \(\prec\)}
			\If{\(u\) is unmarked}
			\State \(C\gets\Call{Visit}{u,\prec}\)
			\If{\(C\neq\varnothing\)}
			\State \Return \(C\)
			\EndIf
			\EndIf
			\EndFor
			
			\State \Return \(\varnothing\)
			\EndFunction
			
\Function{Visit}{$u,\prec$}

			\State Mark \(u\) temporarily
			
			\ForAll{out-neighbors \(v\) of \(u\),
				in increasing order under \(\prec\)}
			
			\If{\(v\) has a temporary mark}
			\State \(C\gets\) the directed path from \(v\) to \(u\)
			in the DFS stack, followed by \((u,v)\)
			\State \Return \(C\)
			\EndIf
			
			\If{\(v\) is unmarked}
			\State \(C\gets\Call{Visit}{v,\prec}\)
			\If{\(C\neq\varnothing\)}
			\State \Return \(C\)
			\EndIf
			\EndIf
			\EndFor
			
			\State Remove the temporary mark from \(u\)
			\State Mark \(u\) permanently
			\State \Return \(\varnothing\)
			\EndFunction
			
		\end{algorithmic}
}	
\end{algorithm}

\endgroup

\subsection{Computational Complexity}

The computational complexity of the proposed method consists of the following components:

\begin{itemize}
	\item \textbf{Markov Blanket estimation:} 
	\(O(np^3)\) per variable using L1-regularized logistic regression.
	
	\item \textbf{CMI computation:} 
	For each variable pair $(X,Y)$, the CMI is computed 
	with conditioning sets $MB(Y)\setminus\{X\}$ and $MB(X)\setminus\{Y\}$. 
	The complexity is therefore 
	\(O\big(n \max(m_X^3, m_Y^3)\big)\), 
	where $m_X = |MB(X)|$ and $m_Y = |MB(Y)|$.
	
	\item \textbf{K2 algorithm with constraints:} 
	The search space is reduced from exponential to polynomial in practice due to 
	candidate parent restrictions.
	
	\item \textbf{Cycle detection and removal:} 
	Depth-First Search (DFS) is applied with complexity \(O(|V|+|E|)\).
\end{itemize}

The overall complexity is dominated by the Markov Blanket estimation phase, 
which remains consistent with previous methods.

\section{Empirical Results}
\label{sec:empirical}
In this section, we present the empirical results of our experiments in detail. To thoroughly evaluate the performance of the proposed algorithm, we use six benchmark network datasets: {Sachs}, {Covid19}, {Child}, {Diarrhoea}, {Mildew}, and {Alarm}. These benchmark Bayesian networks are publicly available in the \texttt{bnlearn} repository\footnote{\url{https://www.bnlearn.com/bnrepository/}}. These networks are selected because they have varying sizes and complexities, which enables a comprehensive assessment of the algorithm under different conditions. The characteristics of these networks are as follows:\\

\noindent
\textbf{Sachs:} A set of 11 variables and 17 edges related to biological networks where causal relationships are defined by a directed graph; commonly used for analyzing cellular signaling pathways.

\vspace{0.3cm}

\noindent
\textbf{Covid19:} Data consisting of 17 variables and 37 causal connections related to indicators and factors influencing the COVID-19 pandemic; used to model the complexities of disease spread and effects.

\vspace{0.3cm}

\noindent
\textbf{Child:} A collection of 20 variables with 25 edges representing various clinical, behavioral, and environmental conditions of children; used to study factors affecting child health.

\vspace{0.3cm}

\noindent
\textbf{Diarrhoea:} Data including 28 variables and 68 edges considering factors and outcomes related to diarrhea; applied in analyzing causes and prevalence of this gastrointestinal disease.

\vspace{0.3cm}

\noindent
\textbf{Mildew:} A dataset of 35 variables and 46 edges investigating environmental factors, mold growth, and conditions of plant disease; used in agriculture and biology studies.

\vspace{0.3cm}

\noindent
\textbf{Alarm:} Data with 37 variables and 46 edges, used for modeling medical alarm systems or other complex systems; commonly applied in risk analysis and clinical decision-making.

\vspace{0.5cm}

Each of these datasets is an example of directed acyclic graphs (DAGs) used for modeling causal relationships and analyzing the complexity of various systems in medical, biological, environmental, and engineering sciences. These structures help provide better understanding of how variables affect each other and the complexity of the data.

\subsection{Comparison with Existing Methods}
To illustrate the performance of the proposed method alongside its competitors, we first present an illustrative experiment using the well‑known Sachs dataset. This dataset serves as a standard benchmark in systems biology and has been extensively employed to assess structure learning algorithms in Bayesian Networks. Unlike synthetic datasets, the Sachs dataset originates from real experimental measurements of protein-signaling pathways in human immune system cells, providing a complex and biologically meaningful test case.

In our analysis, we investigate the Markov Blanket (MB) of target variables using Lasso (L1) regularization. The Lasso penalty induces sparsity in the regression coefficients, which is particularly advantageous for high-dimensional biological data. This property enables the identification of the most influential regulatory proteins while effectively eliminating weak or irrelevant dependencies. To further refine the set of candidate parent nodes within the inferred network, we incorporate the CMI criterion. This information-theoretic measure helps verify whether the identified candidate parents exhibit statistically significant conditional dependencies with the target variable, thereby enhancing the reliability of the inferred parent-child relationships.

\begin{figure}[ht]
	\centering
	\includegraphics[width=4 in]{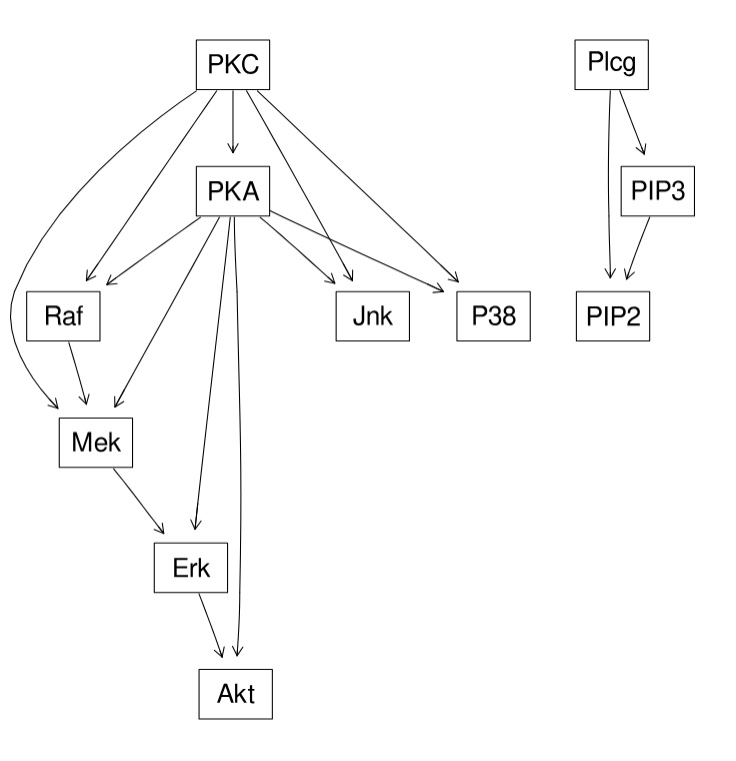}
	\caption{Original network of Sachs.}
	\label{fig2}
\end{figure}

\begin{figure}[ht]
	\centering
	\includegraphics[width=5in,height=3.5in]{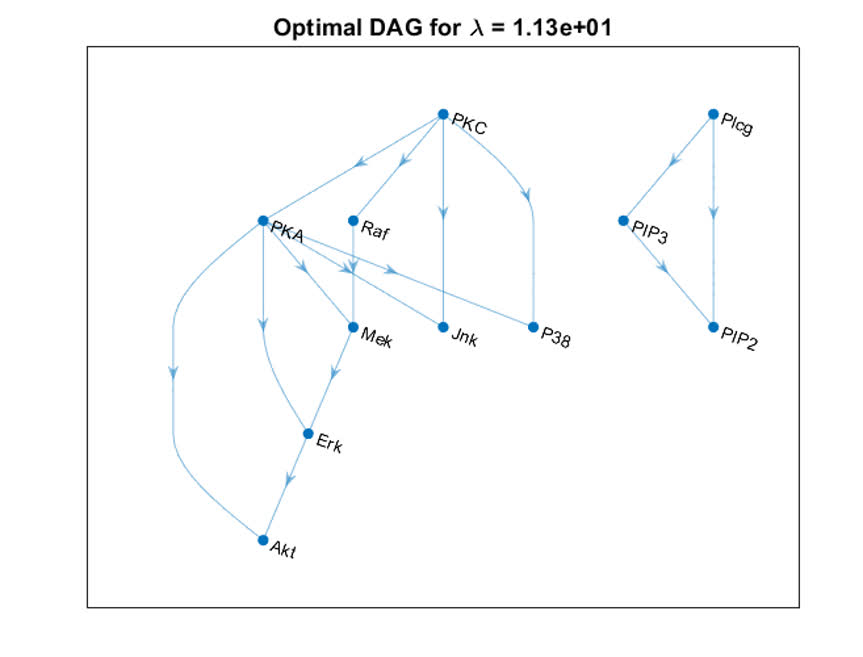}
	\caption{{Sachs network after applying the proposed method.}}
	\label{fig3}
\end{figure}

The Sachs dataset integrates both observational and interventional data, providing a robust benchmark for causal discovery by capturing both direct and indirect protein interactions. Consequently, it provides a suitable testbed for evaluating the ability of our method, which combines Lasso regression with conditional mutual information measures, to recover biologically meaningful network structures. Figure~\ref{fig2} illustrates the original Sachs network, which comprises 11 variables and 17 directed edges. In this study, the analysis specifically focuses on the ``PKA'' node. Figure~\ref{fig3} presents the Sachs network obtained after applying the proposed method. The performance of the proposed method is compared with those of existing approaches, including the method of Ko and Kim~\cite{ko2014} and the Lasso-based (\(L_1\)) approach proposed by Rezaei Tabar \textit{et al.}~\cite{RezaeiTabar2019}.

For clarity, the step-by-step procedures of the existing methods and the proposed approach are summarized below.\\

\begin{tcolorbox}[colback=white, colframe=black]
	\textbf{Steps of the Ko and Kim method \cite{ko2014}:}
	\begin{itemize}
		\item \textit{Step 1}: Compute conditional frequencies.
		\item \textit{Step 2}: Identify candidate parents.
		\item \textit{Step 3}: Apply the K2 algorithm for structure refinement.
	\end{itemize}
\end{tcolorbox}

\begin{tcolorbox}[colback=white, colframe=black]
	\textbf{Steps of the Lasso-based (L1) method \cite{RezaeiTabar2019}:}
	\begin{itemize}
		\item \textit{Step 1}: Identify the Markov Blanket (MB) using \(L_1\)-regularized regression (e.g., ``Mek'' is included in the MB of ``PKA'').
		\item \textit{Step 2}: Evaluate dependency relationships (e.g., ``PKC'' and ``Raf'' are candidate parents of ``Mek'').
		\item \textit{Step 3}: Apply the K2 algorithm to determine the final parent set (e.g., ``PKC'' and ``Raf'' are confirmed as real parents of ``PKA'').
	\end{itemize}
\end{tcolorbox}

\begin{tcolorbox}[colback=white, colframe=black]
	\textbf{Steps of the proposed method:}
	\begin{itemize}
		\item \textit{Step 1}: Identify the Markov Blanket (MB) using \(L_1\)-regularized regression (e.g., ``Mek'' is included in the MB of ``PKA'').
		\item \textit{Step 2}: Evaluate CMI to refine the candidate set (e.g., ``Mek'' is identified as a candidate parent of ``Erk'').
		\item \textit{Step 3}: Apply the K2 algorithm to determine the final network structure (e.g., ``Mek'' is confirmed as a real parent of ``Erk'').
	\end{itemize}
\end{tcolorbox}

\subsection{Results and Analysis}
	To evaluate the performance of the proposed algorithm, the learned network structure is compared with the original network, which serves as the ground-truth Directed Acyclic Graph (DAG). For each benchmark network, synthetic datasets are generated with sample sizes of $1{,}000$, $2{,}000$, $5{,}000$, and $10{,}000$ observations in order to investigate how the algorithm’s accuracy scales with the amount of available data. To ensure robustness and statistical stability, each experiment is independently repeated $100$ times, and all reported results correspond to averages over these runs.
	
	The evaluation focuses on the quality of the inferred network structure relative to the true DAG. Several structural metrics are computed to quantify the level of agreement between the learned and true networks. In particular, the following quantities are considered:
	
	\begin{itemize}
		\item \textit{Correct edges (C):} the number of edges that are correctly identified with their true direction in the learned network;
		\item \textit{Missing edges (M):} the number of edges that exist in the true network but are not recovered in the learned network;
		\item \textit{Reversed edges (R):} the number of edges that are identified between the correct pair of nodes but with an incorrect direction;
		\item \textit{Additional edges (A):} the number of spurious edges that are inferred in the learned network but do not exist in the true network.
	\end{itemize}
	
	An ideal structure learning algorithm maximizes $C$ while minimizing $M$, $R$, and $A$. Based on these quantities, the overall structural error is defined as
	\[
	\text{Error} = M + R + A.
	\]
	
	For a more comprehensive comparison with alternative methods, three widely used performance measures are also reported:
	\begin{itemize}
		\item \textit{Accuracy}, representing the proportion of correctly identified edges relative to all inferred and missed edges:
		\[
		\text{Accuracy} = \frac{C}{C + M + R + A};
		\]
		
		\item \textit{True Positive Rate (TPR)}, measuring the proportion of true edges correctly recovered:
		\[
		\text{TPR} = \frac{C}{T},
		\]
		{where $T$ denotes the total number of true edges in the ground-truth (reference) network. This quantity serves exclusively as the reference denominator for evaluating true-edge recovery and computing the TPR;}
		
		\item \textit{False Positive Rate (FPR)}, quantifying the proportion of incorrectly inferred edges among all absent edges:
		\[
		\text{FPR} = \frac{R + A}{p(p-1) - T},
		\]
		where $p$ denotes the number of nodes in the network and $p(p-1) - T$ is the number of non-existent edges in the true DAG.
	\end{itemize}
	
	Higher values of Accuracy and TPR indicate that the learned structure successfully captures a larger proportion of the genuine dependencies, whereas a lower FPR reflects an effective suppression of spurious edges. To reduce numerical variability and improve consistency across the repeated runs, the results are rounded down where appropriate before aggregation. These metrics collectively provide a clear and quantitative assessment of the proposed method across networks of varying complexity and sample sizes.
	
	Table~\ref{tab:accuracy} reports the Accuracy, TPR, and FPR values obtained by all considered methods across six benchmark networks using the four sample sizes.
	
As observed in Table~\ref{tab:accuracy}, the proposed method consistently achieves a high TPR by correctly recovering most of the true edges, while maintaining a low FPR. These results demonstrate the strong capability of the proposed method to effectively capture the underlying network structure while minimizing spurious or redundant connections. {For example, for the Alarm dataset, which contains 37 nodes and 46 directed edges, when the sample size is $n=10{,}000$, the graphical model estimated by the proposed method contains 46 directed edges. Among the 46 true edges in the reference network, 44 edges are correctly identified, one edge is missing, and no edges are reversed. In addition, the estimated graph contains only one additional edge. Therefore, the corresponding values are $C=44$, $M=2$, $R=0$, and $A=3$. }

These results indicate that the proposed method can identify a large number of correct edges while substantially reducing both missing and additional edges. Overall, the proposed approach demonstrates improved performance on the datasets considered above. These findings support the claim that the proposed scoring function can efficiently infer candidate parent sets.

\begin{figure}[ht]
	\centering
	\includegraphics[width=6in,height=5in]{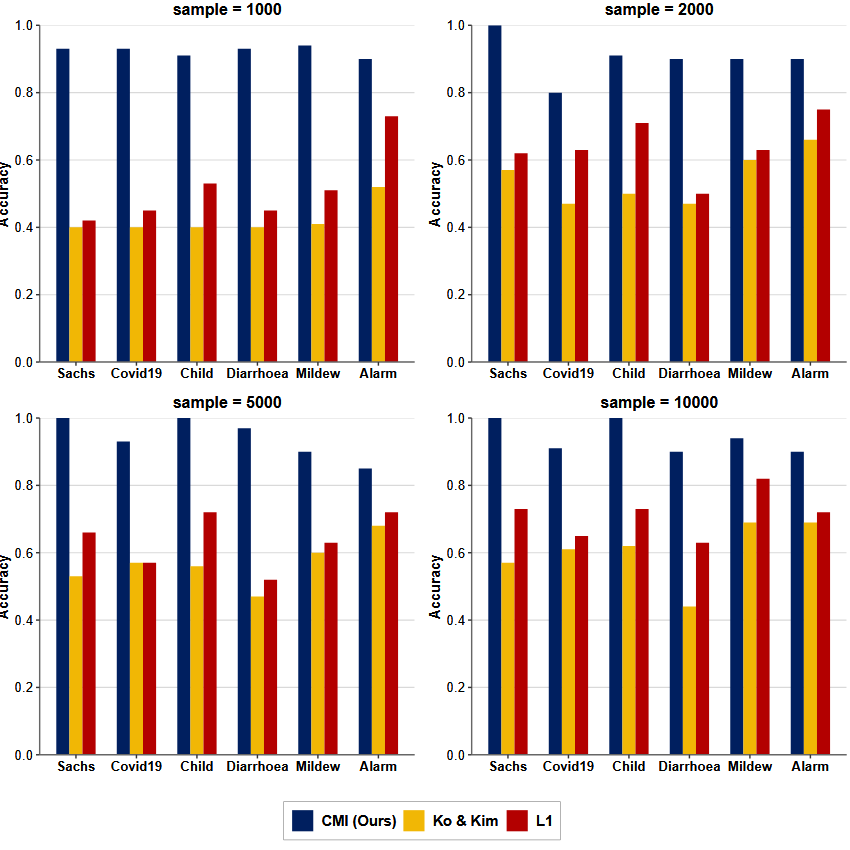}
	\caption{{The Accuracy bar charts of the three considered methods across the six datasets.}}
	\label{fig4}
\end{figure}

The results of the accuracy criteria, as shown in Table~\ref{tab:accuracy} and Figure~\ref{fig4}, indicate that in all datasets and sample sizes, the {proposed method} consistently achieved significantly higher accuracy compared to the other two methods. For the Alarm and Child datasets, especially as the sample size increased, the gap in accuracy between the proposed method and the other methods became more pronounced, reaching the highest levels. In the Mildew and Sachs datasets, the performance of the proposed method remained consistently superior to Ko and Kim\cite{ko2014} and L1 \cite{RezaeiTabar2019}, particularly for larger sample sizes such as 5,000 and 10,000. Overall, increasing the sample size led to higher accuracy in most datasets, and the {proposed method} demonstrated the highest efficiency in all scenarios. These findings confirm the reliability and superiority of the proposed approach compared to existing methods across diverse applications.

\begin{table}[H]
	\centering
	\caption{Accuracy Comparison across Datasets}
	\label{tab:accuracy}
	\footnotesize
	\renewcommand{\arraystretch}{1.2}
	\setlength{\tabcolsep}{4pt}
	{
	\begin{tabular}{@{}lllccccccc@{}}
		\toprule
		Dataset & Sample Size & Method & C & M & R & A & TPR & FPR & Accuracy \\ 
		\midrule
		
		Sachs & 1000  & CMI (Ours)   & 15 & 1 & 0 & 0 & 0.88 & 0.00 & 0.93 \\ 
		&       & L1    & 9 & 3 & 4 & 5 & 0.52 & 0.090 & 0.42 \\ 
		&       & Ko \& Kim     & 8  & 4 & 5 & 3 & 0.47 & 0.080 & 0.40 \\ 
		\cmidrule(l){2-10}
		& 2000  & CMI (Ours)    & 16 & 0 & 0 & 0 & 0.94 & 0.00 & 1.00 \\ 
		&       & L1    & 10  & 2 & 3 & 1 & 0.58 & 0.040 & 0.62 \\ 
		&       & Ko \& Kim     & 8  & 2 & 3 & 3 & 0.47 & 0.060 & 0.57 \\ 
		\cmidrule(l){2-10}
		& 5000  & CMI (Ours)     & 16 & 0 & 0 & 0 & 0.94 & 0.00 & 1.00 \\  
		&       & L1    & 10  & 1 & 3 & 1 & 0.58 & 0.040 & 0.66 \\ 
		&       & Ko \& Kim     & 8  & 2 & 2 & 3 & 0.47 & 0.050 & 0.53 \\ 
		\cmidrule(l){2-10}
		& 10000 & CMI (Ours)    & 16 & 0 & 0 & 0 & 0.94 & 0.00 & 1.00 \\ 
		&       & L1    & 11  & 2 & 1 & 1 & 0.64 & 0.021 & 0.73 \\ 
		&       & Ko \& Kim     & 8  & 2 & 1 & 3 & 0.47 & 0.043 & 0.57 \\ 
		\midrule
		
		Covid19 & 1000  & CMI (Ours)    & 29 & 1 & 0 & 1 & 0.78 & 0.004 & 0.93 \\ 
		&       & L1    & 10 & 3 & 4 & 5  & 0.27 & 0.038 & 0.45 \\ 
		&       & Ko \& Kim     & 8  & 4 & 5 & 3  & 0.21 & 0.034 & 0.40 \\ 
		\cmidrule(l){2-10}
		& 2000  & CMI (Ours)    & 28 & 2 & 0 & 5 & 0.75 & 0.021 & 0.80 \\ 
		&       & L1    & 12  & 3 & 3 & 1  & 0.32 & 0.017 & 0.63 \\ 
		&       & Ko \& Kim     & 8  & 3 & 3 & 3  & 0.21 & 0.025 & 0.47 \\ 
		\cmidrule(l){2-10}
		& 5000  & CMI (Ours)    & 28 & 2 & 0 & 0  & 0.76 & 0.00 & 0.93 \\ 
		&       & L1    & 12  & 1 & 3 & 5  & 0.32 & 0.034 & 0.57 \\ 
		&       & Ko \& Kim     & 8  & 2 & 1 & 3  & 0.21 & 0.017 & 0.57 \\ 
		\cmidrule(l){2-10}
		& 10000 & CMI (Ours)    & 29 & 1 & 0 & 2  & 0.78 & 0.009 & 0.91 \\ 
		&       & L1    & 13  & 0 & 3 & 4  & 0.35 & 0.029 & 0.65 \\ 
		&       & Ko \& Kim     & 8  & 1 & 3 & 1  & 0.21 & 0.017 & 0.61 \\ 
		\midrule
		
		Child & 1000  & CMI (Ours)    & 21 & 2 & 0 & 0 & 0.84 & 0.00 & 0.91 \\ 
		&       & L1    & 14 & 3 & 4 & 5 & 0.56 & 0.025 & 0.53 \\ 
		&       & Ko \& Kim     & 8  & 4 & 5 & 3 & 0.32 & 0.013 & 0.40 \\ 
		\cmidrule(l){2-10}
		& 2000  & CMI (Ours)    & 22 & 1 & 0 & 1 & 0.88 & 0.03 & 0.91 \\ 
		&       & L1    & 15  & 2 & 3 & 1 & 0.60 & 0.011 & 0.71 \\ 
		&       & Ko \& Kim     & 8  & 2 & 3 & 3 & 0.32 & 0.005 & 0.50 \\ 
		\cmidrule(l){2-10}
		& 5000  & CMI (Ours)    & 23 & 0 & 0 & 0 & 0.92 & 0.00 & 1.00 \\ 
		&       & L1    & 16  & 2 & 3 & 1 & 0.64 & 0.011 & 0.72 \\ 
		&       & Ko \& Kim     & 9  & 1 & 3 & 3 & 0.36 & 0.005 & 0.56 \\ 
		\cmidrule(l){2-10}
		& 10000 & CMI (Ours)    & 23 & 0 & 0 & 0 & 0.92 & 0.00 & 1.00 \\ 
		&       & L1    & 17  & 2 & 3 & 1 & 0.68 & 0.011 & 0.73 \\ 
		&       & Ko \& Kim     & 10  & 2 & 1 & 3 & 0.40 & 0.006 & 0.62 \\ 
		
		\bottomrule
	\end{tabular}
}
\end{table}

\centering
\footnotesize
\renewcommand{\arraystretch}{1.2}
\setlength{\tabcolsep}{4pt}
{
\begin{tabular}{lllccccccc}
	\toprule
	{Dataset} & {Sample Size} & {Method} & {C} & {M} & {R} & {A} & {TPR} & {FPR} & {Accuracy} \\ 
	\midrule
	
	Diarrhoea & 1000  & CMI (Ours)   & 28 & 0 & 0 & 2 & 0.41 & 0.003 & 0.93 \\
	&       & L1   & 10 & 3 & 4 & 5  & 0.14 & 0.013 & 0.45 \\
	&       & Ko \& Kim    & 8  & 4 & 5 & 3  & 0.11 & 0.011 & 0.40 \\
	\cline{2-10}
	& 2000  & CMI (Ours)   & 27 & 1 & 0 & 2  & 0.39 & 0.003 & 0.90 \\
	&       & L1   & 12  & 2 & 3 &7  & 0.17 & 0.014 & 0.50 \\
	&       & Ko \& Kim    & 9  & 4 & 3 & 3  & 0.13 & 0.008 & 0.47 \\
	\cline{2-10}
	& 5000  & CMI (Ours)   & 28 & 0 & 0 & 1  & 0.41 & 0.001 & 0.97 \\
	&       & L1   & 13  & 1 & 3 & 8  & 0.19 & 0.015 & 0.52 \\
	&       & Ko \& Kim    & 10  & 1 & 3 & 7  & 0.14 & 0.014 & 0.47 \\
	\cline{2-10}
	& 10000 & CMI (Ours)    & 27 & 1 & 0 & 2  & 0.39 & 0.003 & 0.90 \\
	&       & L1   & 14  & 1 & 3 & 4  & 0.20 & 0.010 & 0.63 \\
	&       & Ko \& Kim    & 11  & 3 & 6 & 5  & 0.16 & 0.015 & 0.44 \\
	\midrule
	
	Mildew & 1000  & CMI (Ours)    & 44 & 3 & 0 & 0 & 0.95 & 0.00 & 0.94 \\
	&       & L1    & 15 & 3 & 4 & 7  & 0.32 & 0.009 & 0.51 \\
	&       & Ko \& Kim     & 13 & 4 & 5 & 9  & 0.28 & 0.012 & 0.41 \\
	\cline{2-10}
	& 2000  & CMI (Ours)    & 45 & 2 & 0 & 3 & 0.97 & 0.003 & 0.90 \\
	&       & L1    & 17  & 2 & 3 & 8  & 0.36 & 0.009 & 0.56 \\
	&       & Ko \& Kim     & 16  & 2 & 3 & 9  & 0.34 & 0.010 & 0.55 \\
	\cline{2-10}
	& 5000  & CMI (Ours)    & 45 & 2 & 0 & 1  & 0.98 & 0.001 & 0.94 \\
	&       & L1    & 21 & 2 & 3 & 7  & 0.45 & 0.008 & 0.63 \\
	&       & Ko \& Kim     & 17 & 2 & 3 & 8  & 0.36 & 0.009 & 0.60 \\
	\cline{2-10}
	& 10000 & CMI (Ours)     & 45 & 2 & 0 & 1  & 0.98 & 0.001 & 0.94 \\
	&       & L1    & 29 & 2 & 3 & 6  & 0.63 & 0.007 & 0.72 \\
	&       & Ko \& Kim     & 18 & 2 & 3 & 7  & 0.39 & 0.008 & 0.69 \\
	\midrule
	
	Alarm & 1000  & CMI (Ours)    & 43 & 3 & 0 & 2 & 0.93 & 0.002 & 0.90 \\
	&       & L1    & 38 & 2 & 8 & 4  & 0.83 & 0.009 & 0.73 \\
	&       & Ko \& Kim     & 13 & 4 & 5 & 3  & 0.28 & 0.006 & 0.52 \\
	\cline{2-10}
	& 2000  & CMI (Ours)    & 41 & 5 & 0 & 0 & 0.90 & 0.00 & 0.90 \\
	&       & L1    & 39  & 1 & 8 & 4  & 0.85 & 0.009 & 0.75 \\
	&       & Ko \& Kim     & 16  & 2 & 3 & 6  & 0.34 & 0.006 & 0.66 \\
	\cline{2-10}
	& 5000  & CMI (Ours)    & 39 & 7 & 0 & 0  & 0.85 & 0.00 & 0.85 \\
	&       & L1    & 41 & 1 & 8 & 7  & 0.89 & 0.012 & 0.72 \\
	&       & Ko \& Kim     & 17 & 2 & 3 & 7  & 0.36 & 0.007 & 0.68 \\
	\cline{2-10}
	& 10000 & CMI (Ours)    & 44 & 2 & 0 & 3  & 0.96 & 0.002 & 0.90 \\
	&       & L1    & 41 & 1 & 8 & 7  & 0.89 & 0.012 & 0.72 \\
	&       & Ko \& Kim     & 18 & 2 & 5 & 3  & 0.39 & 0.006 & 0.69 \\
	\bottomrule
\end{tabular}
}

\bigskip
\justifying

\justifying   
The comparison of time consumption for different methods is presented in Table~\ref{tab:runtime}. This table shows the time required, measured in seconds, to learn the structures for each method. As seen in Table~\ref{tab:accuracy}, both the proposed method and the L1 method \cite{RezaeiTabar2019} demonstrate superior accuracy compared to the Ko and Kim \cite{ko2014}. Therefore, we focus on reporting the time consumption specifically for these two methods. {All algorithms were implemented in \verb|MATLAB|, and the corresponding codes are available from the corresponding author upon request.}

Regarding the statistical analysis, a t-test was conducted to compare the total computational times between the proposed method and the L1 method \cite{RezaeiTabar2019}. The results indicate a statistically significant reduction in runtime in favor of the proposed method ($t(5) = -4.31, p-value < 0.01$).

{Because the search space is constrained, the computational time required for both the node ordering phase and the execution of the K2 algorithm is noticeably reduced — an effect that becomes especially pronounced on high-dimensional datasets. For instance, the considerably longer runtimes observed for the Mildew and Alarm datasets are primarily attributable to their larger numbers of variables: as the variable count grows, the proposed CMI-based method must perform more conditional mutual information calculations and evaluate a greater number of potential relationships among variables, thereby substantially increasing the overall computational cost for these datasets.}

\begin{table}[H]
	\centering
	\caption{Computational Time Comparison (seconds)}
	\label{tab:runtime}
	{
	\begin{tabular}{@{}llllll@{}}
		\toprule
		Dataset & Method & MB Estimation & Parent Selection & K2 Algorithm & Total \\
		\midrule
		Sachs & CMI (Ours) & 15.52 & 0.01 & 0.12 & 15.65 \\
		& L1 & 62.21 & 0.19 & 9.08 & 71.48 \\
		Covid19 & CMI (Ours) & 35.48 & 0.03 & 0.67 & 36.18 \\
		& L1 & 37.27 & 0.58 & 37.85 & 75.70 \\
		CHILD & CMI (Ours) &52.83 & 0.08 & 1.43 & 54.34 \\
		& L1 & 85.46 & 0.19 & 12.33 & 97.98 \\
		Diarrhoea & CMI (Ours) &62.03 & 0.06 &1.40 &63.49 \\
		& L1 & 115.6 & 0.21 & 19.22 & 135.03 \\
		Mildew & CMI (Ours) &97.15 & 0.12 &2.40 & 99.67 \\
		& L1 & 128.83 & 0.47 & 129.30 & 258.60 \\
		Alarm & CMI (Ours) &151.28 & 0.12 &3.36 & 154.76 \\
		& L1 & 173.61 & 0.59 & 174.21 & 348.41 \\
		\bottomrule
	\end{tabular}
}
\end{table}

\subsection{Sensitivity Analysis with Respect to \(\lambda\)}
{
To assess the robustness of the proposed Markov-blanket screening procedure to the choice of the regularization parameter, we conducted a sensitivity analysis on the Sachs network over a wide logarithmically spaced range of \(\lambda\), from \(10^{-4}\) to \(10^{4}\). The results are presented in Figure~\ref{fig:sensitivity_lambda}. For very small values of \(\lambda\), the estimated structure is relatively dense, resulting in a high TPR but also a comparatively high FPR and lower overall Accuracy. As \(\lambda\) increases, the number of additional edges decreases substantially while most of the true edges are retained. Consequently, the TPR remains high and the FPR approaches zero, leading to a marked improvement in Accuracy. The best structural performance is obtained within an intermediate range of \(\lambda\), where the estimated network provides a favorable balance between sparsity and the recovery of true edges. In contrast, excessively large values of \(\lambda\) result in over-regularization and the progressive loss of true edges, causing both TPR and Accuracy to decline sharply.

The value selected by the 5-fold cross-validation procedure for the Sachs network with a sample size of \(n=1000\), \(\lambda=11.3\), lies within this favorable intermediate region of the regularization path. The Sachs network obtained using the proposed method with the cross-validation-selected value \(\lambda=11.3\) is presented in Figure~\ref{fig3}. These results indicate that the proposed method is not unduly sensitive to the choice of \(\lambda\), as satisfactory structural performance is observed over a relatively broad range of intermediate values. Moreover, the cross-validation procedure selects a value within this structurally stable region.

\begin{figure}[htbp]
	\centering
	
	\begin{subfigure}{0.488\textwidth}
		\centering
		\includegraphics[width=\textwidth]{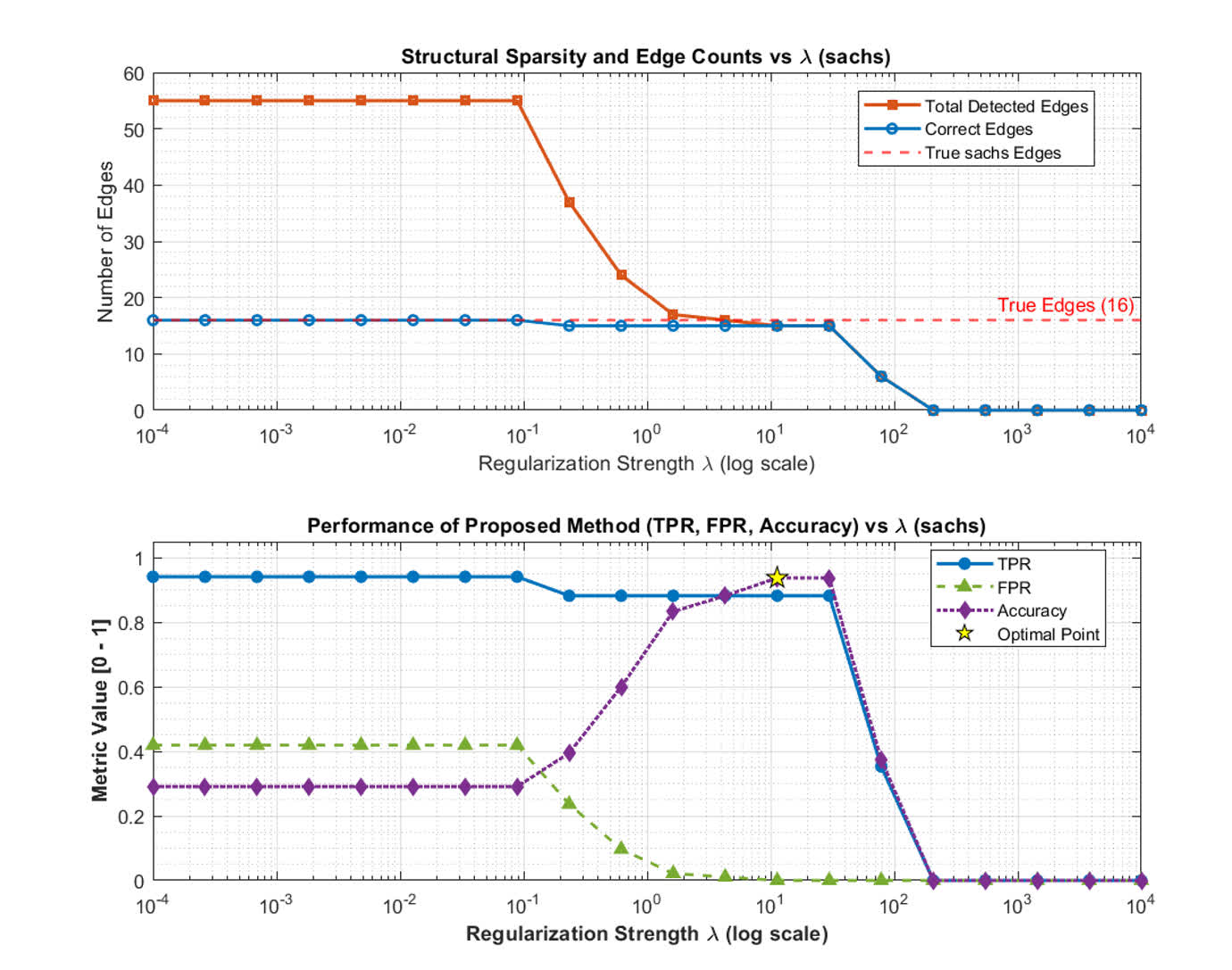}
		\caption{$n=1000$}
		\label{fig:n1000}
	\end{subfigure}
	\hspace{0.005\textwidth}
	\begin{subfigure}{0.488\textwidth}
		\centering
		\includegraphics[width=\textwidth]{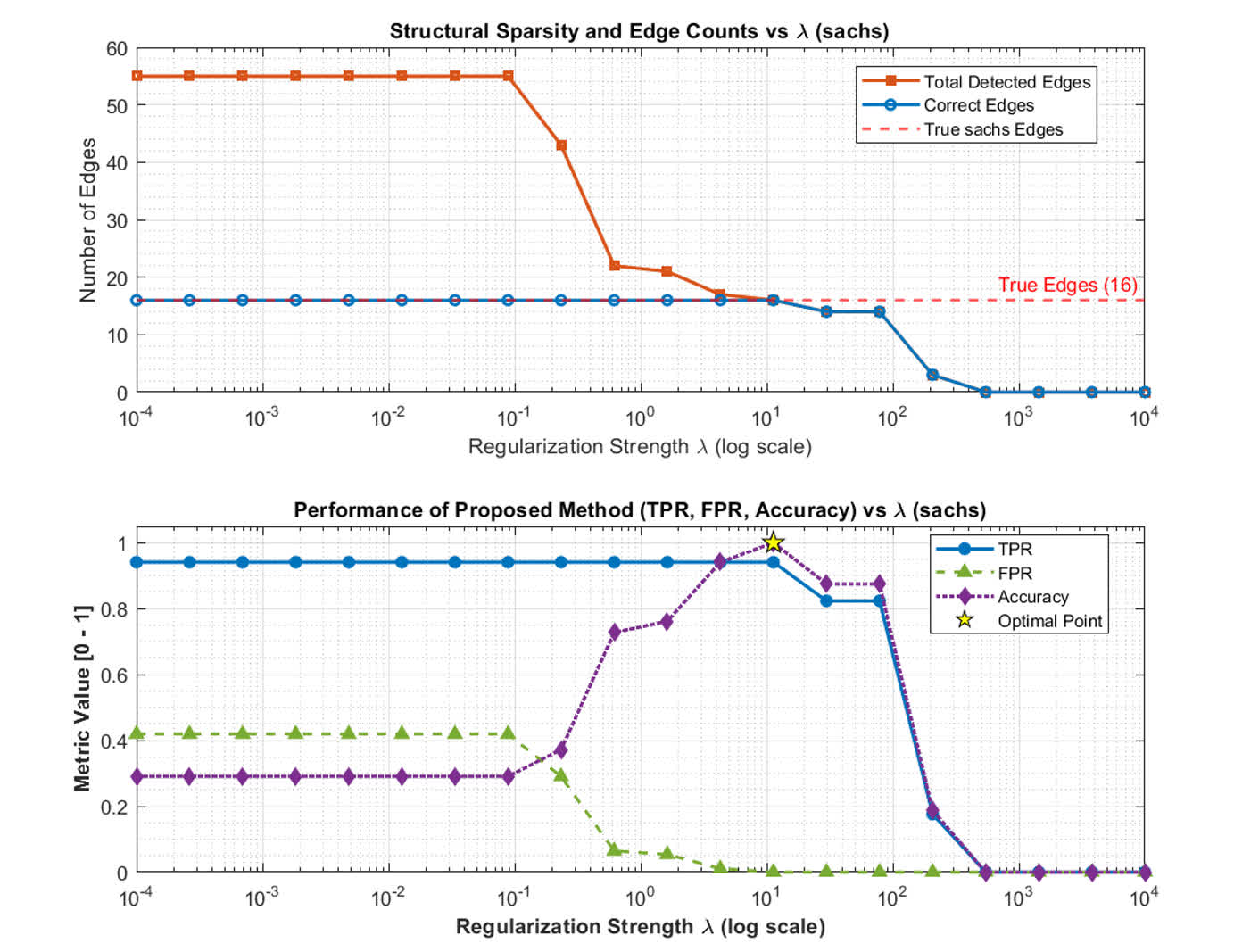}
		\caption{$n=2000$}
		\label{fig:n2000}
	\end{subfigure}
	
	\vspace{0.4cm}
	
	\begin{subfigure}{0.488\textwidth}
		\centering
		\includegraphics[width=\textwidth]{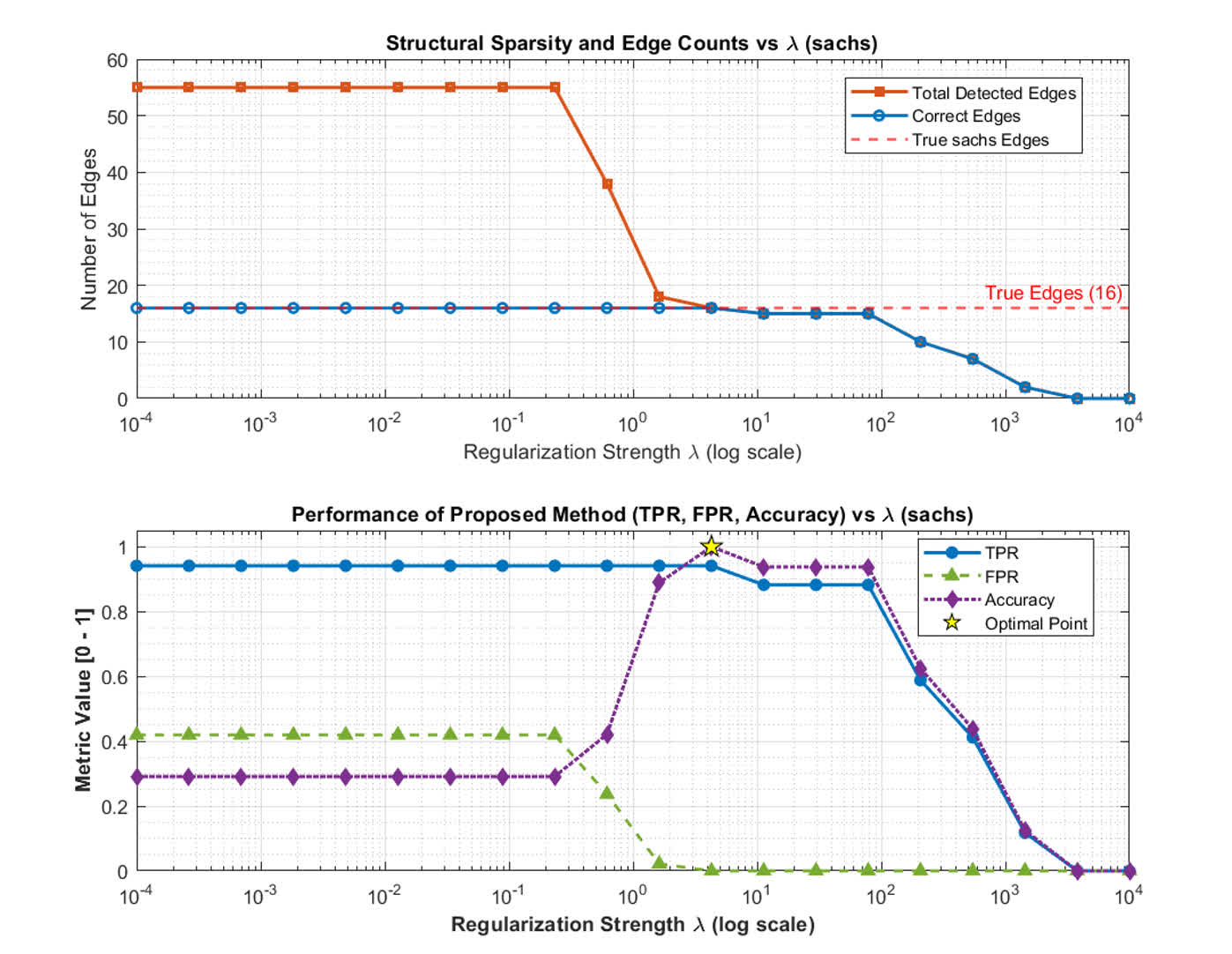}
		\caption{$n=5000$}
		\label{fig:n5000}
	\end{subfigure}
	\hspace{0.005\textwidth}
	\begin{subfigure}{0.488\textwidth}
		\centering
		\includegraphics[width=\textwidth]{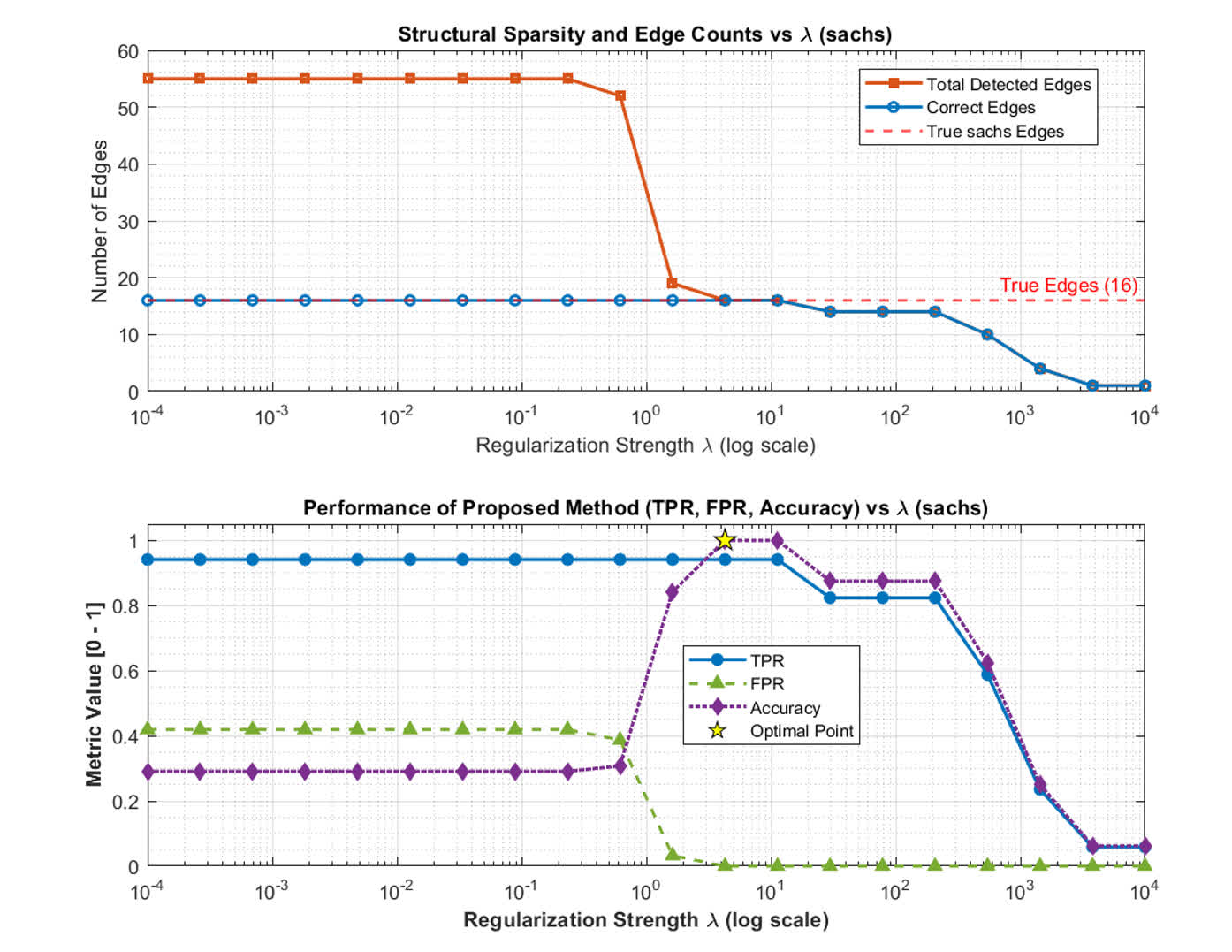}
		\caption{$n=10000$}
		\label{fig:n10000}
	\end{subfigure}
	
	\caption{Sensitivity analysis of the proposed method with respect to the regularization parameter $\lambda$ under different sample sizes for the Sachs network.}
	\label{fig:sensitivity_lambda}
\end{figure}
}

\section{Concluding Remarks}
\label{sec:conclusion}
 This study introduces a comprehensive and principled framework for Bayesian network structure learning that integrates two synergistic components: (i) an L1‑regularized Markov Blanket estimation procedure, yielding a sparse yet informative representation of conditional dependencies, and (ii) a CMI‑based parent selection criterion designed to preserve only statistically significant relationships in the resulting network.
	
Extensive experimental analyses across multiple benchmark datasets demonstrate that the proposed approach consistently enhances the accuracy, precision, and overall structural quality of learned networks relative to existing methods.The CMI-driven parent selection mechanism is particularly effective in suppressing spurious or misleading connections, thereby enhancing the reliability of the inferred statistical and probabilistic dependencies. These findings collectively underscore the robustness and generalizability of the proposed method across both low‑ and high‑dimensional settings.
	
	It should be emphasized that L1‑regularized logistic regression does not, in general, guarantee exact recovery of the true Markov Blanket. As LASSO is fundamentally a predictive feature‑selection technique, it may omit relevant parents or include non‑blanket variables under certain correlation structures. Consequently, in our framework, LASSO serves merely as an initial screening mechanism to identify a plausible candidate neighborhood. Subsequent entropy‑reduction and CMI‑based scoring stages further refine this candidate set, mitigating potential inclusion or exclusion errors. Achieving exact Markov Blanket recovery would, however, require stronger assumptions regarding sparsity and regularity.
	
	Moreover, as expected, performance degrades when the sample size is extremely limited (e.g., 100–200 observations) due to the inherent instability of conditional dependency estimation under small‑sample regimes.
	
	Finally, although conditional mutual information is theoretically capable of capturing both linear and nonlinear dependencies, the reliance on an L1‑regularized logistic pre‑filtering step may occasionally fail to retain purely nonlinear associations. Nevertheless, once variables pass this preliminary screening, the CMI‑based evaluation stage effectively captures a broad spectrum of dependency structures, enabling robust network discovery across diverse application domains such as computational biology, econometrics, and social sciences.

\section*{Acknowledgments}
We would like to thank the Associate Editor and anonymous reviewers for their constructive feedback and suggestions that helped improve this paper.

\section*{Statements and Declarations}
\vspace{0.3cm}

\noindent\textbf{Conflict of interest} The authors declare that they have no financial or non-financial interests.\\

\noindent\textbf{Funding information} - No funding was received.


\begin{thebibliography}{20}
	\bibitem{ai2017}
	Ai, X. (2017). Node importance ranking of complex networks with entropy variation. \textit{Entropy}, 19(7), 303.
	
	\bibitem{brown2012}
	Brown, G., Pocock, A., Zhao, M. J., Luján, M. (2012). Conditional likelihood maximisation: a unifying framework for information theoretic feature selection. \textit{Journal of Machine Learning Research}, 13, 27-66.
	
	\bibitem{chen2008}
	Chen, X. W., Anantha, G., Lin, X. (2008). Improving Bayesian network structure learning with mutual information-based node ordering in the K2 algorithm. \textit{IEEE Transactions on Knowledge and Data Engineering}, 20(5), 628-640.
	
	\bibitem{cheng2002}
	Cheng, J., Greiner, R., Kelly, J., Bell, D., Liu, W. (2002). Learning Bayesian networks from data: An information-theory based approach. \textit{Artificial Intelligence}, 137(1-2), 43-90.
	
	\bibitem{chickering2002}
	Chickering, D. M. (2002). Optimal structure identification with greedy search. \textit{Journal of Machine Learning Research}, 3, 507-554.
	
	\bibitem{cooper1992}
	Cooper, G. F., Herskovits, E. (1992). A Bayesian method for the induction of probabilistic networks from data. \textit{Machine Learning}, 9(4), 309-347.
	
	\bibitem{cormen2001}
	Cormen, T. H. (2001).
	\textit{Introduction to Algorithms},
	Vol.~6, MIT Press, Cambridge.
	
	\bibitem{cover2006}
	Cover, T. M., Thomas, J. A. (2006). \textit{Elements of Information Theory}. John Wiley \& Sons.
	
	\bibitem{fu2012}
	Fu, F. (2012). \textit{Sparse Causal Network Estimation with Experimental Intervention}, UCLA
	
	\bibitem{friedman1998}
	Friedman, N., Goldszmidt, M. (1998). Learning Bayesian networks with local structure, \textit{Learning in Graphical Models} 421-459. 
	
	\bibitem{Fallahnejad2025}
	Fallahnejad, M., Rezaeitabar, V. \& Kazemi, M. (2025). A Generalized K2 Algorithm for Learning Bayesian Network Structures Using Ridge Regression. \textit{Lobachevskii Journal of Mathematics}, 46, 1567–1579.
	
	\bibitem{Fallahnejad2025-2}
	Fallahnejad, M., Rezaeitabar, V. \& Kazemi, M. (2025). Elastic Net - Based K2 Algorithm for Bayesian Network Structure Learning. \textit{Statistics}, 60(4), 1044--1062.
	
	\bibitem{heckerman1995}
	Heckerman, D. (1995). A tutorial on learning with Bayesian networks. \textit{Microsoft Research Technical Report MSR-TR-95-06}.
	
	\bibitem{holland1977}
	Holland, P. W., Welsch, R. E. (1977). Robust regression using iteratively reweighted least-squares. \textit{Communications in Statistics---Theory and Methods}, 6(9), 813--827.
	
	\bibitem{hruschka2007}
	Hruschka Jr, E. R., Ebecken, N. F. (2007). Towards efficient variables ordering for Bayesian networks classifier. \textit{Data \& Knowledge Engineering}, 63(2), 258-269.
	
	\bibitem{hsu2002}
	Hsu, W. H., Guo, H., Perry, B. B., Stilson, J. A. (2002). A permutation genetic algorithm for variable ordering in learning Bayesian networks from data. \textit{Proceedings of GECCO}.
	
	\bibitem{ko2014}
	Ko, S., Kim, D. W. (2014). An efficient node ordering method using the conditional frequency for the K2 algorithm. \textit{Pattern Recognition Letters}, 40, 80-87.
	
	\bibitem{larranaga1996}
	Larranaga, P., Kuijpers, C. M., Murga, R. H., Yurramendi, Y. (1996). Learning Bayesian network structures by searching for the best ordering with genetic algorithms. \textit{IEEE Transactions on Systems, Man, and Cybernetics}, 26(4), 487-493.
	
	\bibitem{pearl1988}
	Pearl, J. (1988). \textit{Probabilistic Reasoning in Intelligent Systems: Networks of Plausible Inference}. Morgan Kaufmann Publishers.
	
	\bibitem{RezaeiTabar2019}
	Rezaei Tabar, V., Zareifard, H., Salimi, S., Plewczynski, D. (2019). An empirical Bayes approach for learning directed acyclic graph using MCMC algorithm. \textit{Statistical Analysis and Data Mining: The ASA Data Science Journal}, 12(5), 394-403.
	
	\bibitem{tabar2018}
	Rezaei Tabar, V., Eskandari, F., Salimi, S., Zareifard, H. (2018). Finding a set of candidate parents using dependency criterion for the K2 algorithm. \textit{Pattern Recognition Letters}, 111, 23-29.
	
	\bibitem{schmidt2010}
	Schmidt, M. (2010). \textit{Graphical Model Structure Learning with L1-Regularization}. University of British Columbia.
	
	\bibitem{scutari2010}
	Scutari, M. (2010). Learning Bayesian networks with the bnlearn R package. \textit{Journal of Statistical Software}, 35(3), 1-22.
	
	\bibitem{spirtes2000}
	Spirtes, P., Glymour, C., Scheines, R. (2000). \textit{Causation, Prediction, and Search}. MIT Press.
	
	\bibitem{teyssier2005}
	Teyssier, M., Koller, D. (2005). Ordering-based search: A simple and effective algorithm for learning Bayesian networks. \textit{Proceedings of UAI}.
	
	\bibitem{tibshirani1996}
	Tibshirani, R. (1996). Regression shrinkage and selection via the lasso. \textit{Journal of the Royal Statistical Society: Series B (Methodological)}, 58(1), 267–288.
	
	\bibitem{tsamardinos2003}
	Tsamardinos, I., Aliferis, C. F., Statnikov, A. (2003). Time and sample efficient discovery of Markov blankets and direct causal relations. \textit{Proceedings of KDD}.
	
	\bibitem{Yuan2023}
	Yuan, X., Song, W., Li, Y., Wang, Q., Qing, J., Zhi, W., \ldots Li, Y. (2023). Using Bayesian networks with tabu algorithm to explore factors related to chronic kidney disease with mental illness: A cross-sectional study. \textit{Math Biosci Eng}, 20(9), 16194-16211. doi:10.3934/mbe.2023723
	
	\bibitem{Zhu2004}
	Zhu, J. and Hastie, T. (2004) Classification of gene microarrays by penalized logistic regression. Biostatistics, 5,427-444.
	
	\bibitem{Zhou2023}
	Zhou, X., Sun, P., Wang, B., Li, M., Tong, R. (2023). Capturing and quantifying the aggregate effects of multi-source factors affecting miners' health and well-being: Construction of Bayesian belief networks. \textit{Stress Health}. doi:10.1002/smi.3336
	
\end{thebibliography}
\end{document}